\documentclass[conference]{IEEEtran}
\IEEEoverridecommandlockouts
\usepackage{cite}
\usepackage{amsmath,amssymb,amsfonts}
\usepackage{graphicx}
\usepackage{subcaption}
\usepackage{graphicx}
\usepackage{xcolor}

\usepackage{textcomp}
\usepackage{hyperref}
\usepackage{booktabs}
\usepackage[normalem]{ulem}
\usepackage{xcolor}
\usepackage{algorithm}
\usepackage{algpseudocode}
\usepackage[colorinlistoftodos]{todonotes} %

\def\BibTeX{{\rm B\kern-.05em{\sc i\kern-.025em b}\kern-.08em
    T\kern-.1667em\lower.7ex\hbox{E}\kern-.125emX}}
\begin{document}

\title{Computationally Efficient Predictive Control for Tendon-Driven Steerable Needles\thanks{This work has been submitted to the 2027 American Control Conference (ACC) for possible publication.}}

\author{Mohammad Afrazi$^{1}$,
Behnam Moradkhani$^{2}$,
Pejman Kheradmand$^{2}$,
Yash Chitalia$^{2}$, Joanna D. Bertram$^{*, 1}$%

\thanks{$^{1}$M. Afrazi and J. D. Bertram are with the
Thomas Lord Department of Mechanical Engineering and
Materials Science, Duke University, Durham, NC 27708, USA.
E-mail: {\tt\footnotesize mohammad.afrazi@duke.edu},
{\tt\footnotesize joanna.d.bertram@duke.edu}.}%
\thanks{$^{2}$B. Moradkhani, P. Kheradmand, and Y. Chitalia
are with the Department of Mechanical Engineering,
University of Louisville, Louisville, KY 40292, USA.
E-mail: {\tt\footnotesize behnam.moradkhani@louisville.edu}, {\tt\footnotesize pejman.kheradmand@louisville.edu}, {\tt\footnotesize yash.chitalia@louisville.edu}.}%
\thanks{$^{*}$ Corresponding Author: Joanna D. Bertram
}
}

\maketitle

\begin{abstract}
Accurate steering of tendon-driven needles requires controllers that accommodate coupled kinematics and input constraints at low computational cost. This paper develops an analytically condensed predictive controller for the OncoReach steerable stylet. A frozen input-matrix predictor, combined with a restriction to one free input vector, yields a four-variable optimization with horizon-independent coefficient assembly and storage. A dynamic line-of-sight reference encourages heading alignment throughout the approach, while input smoothing discourages abrupt steering changes. A soft second-order cone constraint promotes nominal tracking-error contraction, and the analysis establishes relaxed feasibility and a conditional error bound accounting for slack and prediction mismatch. Simulations using the continuous-time bilinear plant demonstrate successful fixed-target positioning with smaller terminal errors and substantially lower reconstructed tendon demands than the evaluated bilinear MPC configuration. The proposed controller distributes steering over the approach, reducing reliance on terminal corrections. Total simulation runtime remains approximately constant across the tested horizons. These results support computationally efficient nominal positioning with reduced reconstructed actuation demands for the evaluated settings.\end{abstract}

\section{Introduction}

\begin{figure}
\centering
\includegraphics[width=0.95\columnwidth]
{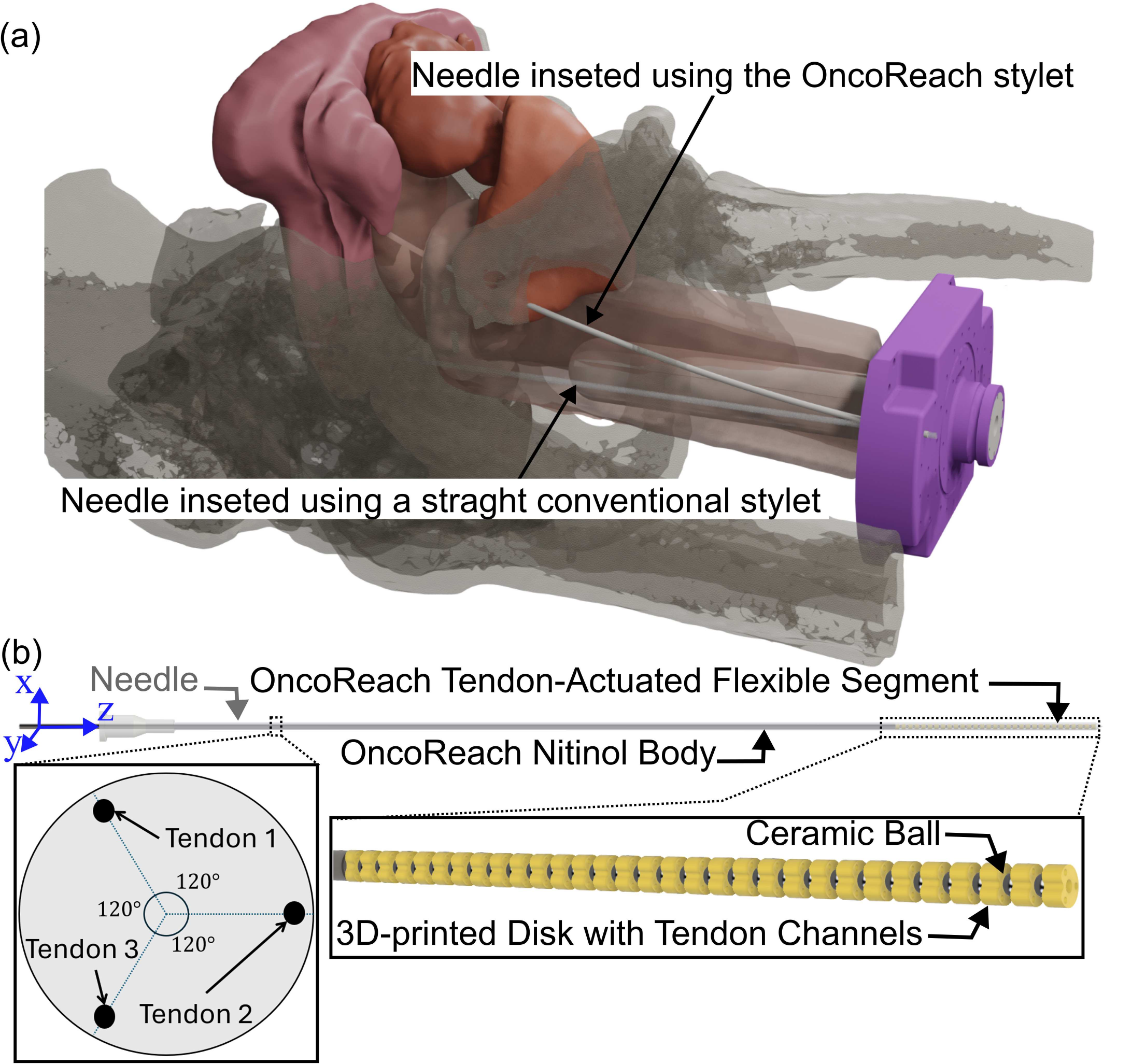}
\caption{OncoReach steerable stylet: (a) curved insertion compared with a conventional straight needle trajectory; (b) nitinol body and tendon-actuated articulated tip inside a plastic ISBT needle.}
\label{fig:OncoReach_overview}
\end{figure}

High-dose-rate interstitial brachytherapy delivers localized radiation while limiting exposure to adjacent organs at risk \cite{chargari2019brachytherapy,koh2019cervical}.  Conventional straight needles restrict access around anatomical obstacles and to irregular target regions, potentially compromising dose coverage \cite{kheradmand2026bilinear,shahmoradi2022cervical}. Steerable needles offer curved insertion paths, as illustrated by the comparison between OncoReach-assisted and conventional straight needle insertion in Figure~\ref{fig:OncoReach_overview}(a). Surveys of steering approaches emphasize that the choice of mechanism involves weighing achievable steerability against clinical acceptability \cite{duan2024survey}. Bevel-tipped designs exploit asymmetric tissue interaction \cite{webster2006nonholonomic}, whereas tendon-driven stylets provide tip articulation. The OncoReach stylet, shown in Figure~\ref{fig:OncoReach_overview}(b), combines a nitinol body with a tendon-actuated ceramic articulated section to support steering within standard 15-gauge ISBT needles \cite{kheradmand2026bilinear,kheradmand2024towards}.

Model predictive control (MPC) accommodates coupled needle dynamics and input constraints \cite{hussain2025model}. For bevel-tip needles, Hussain et al.~\cite{hussain2025model} combined MPC with hierarchical supervisory logic to smooth axial rotation and reduce abrupt needle flips, reporting reduced tissue trauma and submillimeter targeting errors in simulation. Existing bilinear MPC for OncoReach optimizes a sequence of virtual inputs, with the number of decision variables growing with the prediction horizon \cite{kheradmand2026bilinear}. Longer horizons therefore increase the online optimization size, potentially challenging implementation within the available sampling interval. Computational cost has traditionally confined online MPC largely to slow-dynamics applications, and solvers tailored to the MPC problem structure can reduce solve times by roughly two orders of magnitude relative to generic optimizers \cite{wang2010fast}. Nevertheless, the size of the underlying optimization problem still grows with the prediction horizon. This motivates a formulation that reduces computational cost while preserving useful tracking behavior and input constraints.

The proposed formulation draws on the OncoReach bilinear model of \cite{kheradmand2026bilinear, webster2006nonholonomic} and the analytical Karush--Kuhn--Tucker (KKT) reduction and contractive control framework of \cite{martinez2026computationally}. A frozen input-matrix approximation enables exact elimination of the predicted states, but the resulting full-sequence problem still contains a horizon-dependent number of input variables. We therefore introduce an additional restriction: only the current input is optimized, while all remaining planned inputs are fixed at zero. This yields a fixed-dimensional problem with closed-form coefficients, although it generally changes the optimum relative to full-sequence control. The horizon consequently accumulates tracking penalties rather than extending the sequence of planned movements. At each subsequent sampling instant, the model and reference are updated and the current input is reoptimized.

The adaptation to OncoReach also requires addressing state-dependent kinematics and a moving heading reference. A dynamically updated line-of-sight objective encourages steering despite the loss of steering-to-position coupling in the frozen predictor. Furthermore, the contraction analysis explicitly accounts for optimized slack, reference-estimation error, and the discrepancy between Euler prediction and continuous-time plant propagation. This guarantees a conditional tracking-error bound.

The main contributions of this work are:
\begin{itemize}
    \item An analytically condensed, restricted predictive formulation for OncoReach with three virtual-input variables and one slack variable. Closed-form coefficients permit $\mathcal O(1)$ assembly and storage with respect to prediction horizon length.

    \item A soft SOC contraction formulation with relaxed feasibility and optimizer uniqueness under the stated assumptions, together with a conditional error bound incorporating slack and prediction mismatch.

    \item A numerical evaluation of the proposed controller against bilinear MPC, quantifying terminal positioning errors and reconstructed tendon demands, together with a horizon benchmark assessing computational scaling. The evaluated configuration achieves smaller terminal errors and lower tendon demands, with approximately constant runtime across the tested horizons. 
\end{itemize}

\section{Problem Description and Control Formulation}

\subsection{Kinematics and Tracking Objective}

The OncoReach stylet is modeled using the bilinear kinematics in \cite{kheradmand2026bilinear, webster2006nonholonomic}:
\begin{equation}
\begin{aligned}
\dot s
&=\left(u_s\mathcal B_1+u_x\mathcal B_2
+u_y\mathcal B_3\right)s,\\
s&=[p^\top,\hat d^\top]^\top
\in\mathbb R^3\times\mathbb S^2,
\end{aligned}
\label{eq:sec2_continuous}
\end{equation}
where $p$ denotes the tip position and $\hat d$ its unit heading. The virtual control vector $\mathbf u=[u_s,u_x,u_y]^\top$ comprises the insertion speed and two bending rates. The constant matrices $\mathcal B_i$ describe their effects on the state, and the corresponding curvature--tension relationship is given in \cite{kheradmand2026bilinear}.

Forward Euler discretization with sampling period $T_s$ gives $
s_{k+1}=s_k+\mathbf B(s_k)\mathbf u_k,$ where $\mathbf B(s)=T_s[\mathcal B_1s\;\mathcal B_2s\;\mathcal B_3s].
\label{eq:sec2_euler}
$
Freezing $\mathbf B_k=\mathbf B(s_k)$ over the horizon yields
\begin{equation}
s_{k+i|k}
=s_k+\mathbf B_k\sum_{j=0}^{i-1}\mathbf u_{k+j|k},
\quad i=1,\ldots,T.
\label{eq:sec2_rollout}
\end{equation}
Predictions lie in $\mathbb R^6$, since this approximation does not generally preserve unit heading.

For fixed-target positioning, the tracking reference combines the desired tip position with a heading directed toward the target. For a target $p_{\mathrm{ref}}$ satisfying $\|p_{\mathrm{ref}}-p_k\|_2\ge\varepsilon_p>0$, we define
\begin{equation}
\begin{aligned}
\hat d_{\mathrm{ref},k}
&=\frac{p_{\mathrm{ref}}-p_k}
{\|p_{\mathrm{ref}}-p_k\|_2},\\
s_{\mathrm{ref},k}
&=[p_{\mathrm{ref}}^\top,
\hat d_{\mathrm{ref},k}^\top]^\top.
\end{aligned}
\label{eq:sec2_heading_reference}
\end{equation}
This reference is recomputed at each active control step and held fixed within the tracking objective during optimization. Once $\|p_{\mathrm{ref}}-p_k\|_2<\varepsilon_p$, control terminates without evaluating the normalized heading reference.

The heading component is particularly important for the frozen prediction model. Its position prediction satisfies
$
p_{k+i|k}
=p_k+T_s\hat d_k
\sum_{j=0}^{i-1}u_{s,k+j|k},
$
so the bending inputs affect predicted heading but not predicted position. Penalizing heading error therefore provides an explicit incentive to align the needle with the target, although it does not recover the steering-to-position coupling omitted by the approximation.

The tracking objective balances position and heading errors against virtual-input effort:
\begin{equation}
J_k=\frac12\sum_{i=1}^{T}
\left(
\|s_{k+i|k}-s_{\mathrm{ref},k}\|_{Q_i}^{2}
+\|\mathbf u_{k+i-1|k}\|_R^{2}
\right),
\label{eq:sec2_cost}
\end{equation}
where $Q_i=Q$ for $i<T$ and $Q_T=P$. The stage weight $Q=\operatorname{blkdiag}(Q_p,Q_d)\succeq0$ assigns separate penalties to position and heading errors, while $P\succeq0$ and $R\succ0$ weight the terminal error and input effort, respectively. All weighting matrices are symmetric. For $T=1$, the objective reduces to the terminal state penalty and the current input penalty.

\subsection{KKT System and Exact Condensation}
\label{sec:kkt_derivation}

Motivated by the analytical KKT reduction in \cite{martinez2026computationally}, we derive an equivalent input-only formulation by eliminating the predicted states and Lagrange multipliers of the frozen model. For this derivation, all $T$ predicted inputs remain free, input inequalities are temporarily omitted, and $\mathbf B_k$ and $s_{\mathrm{ref},k}$ are fixed. The additional restriction to a single free input vector is introduced in the following subsection.

Define the stacked quantities
\begin{equation}
\begin{aligned}
\bar s &= \operatorname{col}(s_{k+1|k},\ldots,s_{k+T|k}), &
\bar{\mathbf u} &= \operatorname{col}(\mathbf u_{k|k},\ldots,\mathbf u_{k+T-1|k}),\\
\bar s_{\mathrm{ref},k} &= \mathbf 1_T\otimes s_{\mathrm{ref},k}, &
\bar{\mathbf Q} &= \operatorname{blkdiag}(I_{T-1}\otimes Q,\,P),
\end{aligned}
\end{equation}
together with $\bar R=I_T\otimes R$ and $\bar{\mathbf B}=I_T\otimes\mathbf B_k$, where $\operatorname{col}(\cdot)$ stacks vertically and $\bar{\mathbf Q}=P$ for $T=1$. The objective becomes
\begin{equation}
J_k=\tfrac12\|\bar s-\bar s_{\mathrm{ref},k}\|_{\bar{\mathbf Q}}^2+\tfrac12\|\bar{\mathbf u}\|_{\bar R}^2.
\end{equation}

Let $D_T$ have $-1$ on its diagonal, $1$ on its first subdiagonal, and zeros elsewhere. Then
\begin{equation}
\begin{aligned}
D\bar s+\bar{\mathbf B}\bar{\mathbf u}+q_k&=0,\\
D=D_T\otimes I_6,\qquad q_k&=e_1\otimes s_k,
\end{aligned}
\label{eq:kkt_stacked_dynamics}
\end{equation}
where $e_1=[1,0,\ldots,0]^\top\in\mathbb R^T$. The vector $q_k$ incorporates the initial state, so these constraints recover $s_{k+i|k}+\mathbf B_k\mathbf u_{k+i|k} -s_{k+i+1|k}=0$ for $i=0,\ldots,T-1$, with $s_{k|k}=s_k$.

Assigning a multiplier $\lambda_{k+i+1|k}\in\mathbb R^6$ to each prediction constraint and collecting them as $\bar\lambda=\operatorname{col}
(\lambda_{k+1|k},\ldots,\lambda_{k+T|k})$ gives the Lagrangian
\begin{equation}
\mathcal L=J_k+\bar\lambda^\top
(D\bar s+\bar{\mathbf B}\bar{\mathbf u}+q_k).
\label{eq:kkt_lagrangian}
\end{equation}
Differentiation with respect to the predicted
states, multipliers, and inputs yields
\begin{equation}
\begin{aligned}
\nabla_{\bar s}\mathcal L
&=\bar{\mathbf Q}(\bar s-\bar s_{\mathrm{ref},k})
+D^\top\bar\lambda=0,\\
\nabla_{\bar\lambda}\mathcal L
&=D\bar s+\bar{\mathbf B}\bar{\mathbf u}+q_k=0,\\
\nabla_{\bar{\mathbf u}}\mathcal L
&=\bar R\bar{\mathbf u}
+\bar{\mathbf B}^\top\bar\lambda=0.
\end{aligned}
\label{eq:kkt_conditions}
\end{equation}
These stationarity and feasibility conditions
form the symmetric KKT system
\begin{equation}
\begin{bmatrix}
\bar{\mathbf Q}&D^\top&0\\
D&0&\bar{\mathbf B}\\
0&\bar{\mathbf B}^\top&\bar R
\end{bmatrix}
\begin{bmatrix}
\bar s\\ \bar\lambda\\ \bar{\mathbf u}
\end{bmatrix}
=
\begin{bmatrix}
\bar{\mathbf Q}\bar s_{\mathrm{ref},k}\\
-q_k\\0
\end{bmatrix}.
\label{eq:kkt_full_system}
\end{equation}
The zero state--input blocks arise because the objective has no mixed state--input terms and the prediction constraints are affine. The zero multiplier block follows from the linear dependence of the Lagrangian on $\bar\lambda$. For this convex equality-constrained problem, the KKT conditions are necessary and sufficient for optimality.

Condensation proceeds by solving the prediction constraints for the states and then eliminating the multipliers from input stationarity. Since $D$ is nonsingular, the second block row of \eqref{eq:kkt_full_system} gives
\begin{equation}
\bar s
=-D^{-1}q_k-D^{-1}\bar{\mathbf B}\bar{\mathbf u}.
\label{eq:cond_eliminate_states}
\end{equation}
Let $L_T$ denote the lower-triangular matrix with ones on and below its diagonal. Using $D^{-1}=-L_T\otimes I_6$, we obtain
\begin{equation}
\begin{aligned}
F_k&:=-D^{-1}\bar{\mathbf B}
=L_T\otimes\mathbf B_k,\\
-D^{-1}q_k
&=(L_Te_1)\otimes s_k
=\mathbf1_T\otimes s_k.
\end{aligned}
\end{equation}
The predicted states therefore admit the explicit input-dependent representation
\begin{equation}
\bar s=\mathbf1_T\otimes s_k+F_k\bar{\mathbf u}.
\label{eq:closed_form_state_map}
\end{equation}
Here, the lower-triangular structure of $F_k$ captures the cumulative effect of each input on subsequent predicted states.

To eliminate the multipliers, the first block row of \eqref{eq:kkt_full_system} gives
\begin{equation}
\bar\lambda
=-D^{-\top}\bar{\mathbf Q}
(\bar s-\bar s_{\mathrm{ref},k}).
\label{eq:cond_eliminate_costates}
\end{equation}
Substituting into input stationarity and using $F_k^\top=-\bar{\mathbf B}^\top D^{-\top}$ yields
\begin{equation}
\bar R\bar{\mathbf u}
+F_k^\top\bar{\mathbf Q}
(\bar s-\bar s_{\mathrm{ref},k})=0.
\end{equation}
With $e_k=s_k-s_{\mathrm{ref},k}$, the state mapping in \eqref{eq:closed_form_state_map} expresses the stacked tracking error as
\begin{equation}
\bar s-\bar s_{\mathrm{ref},k}
=\mathbf1_T\otimes e_k+F_k\bar{\mathbf u}.
\end{equation}
Substitution then gives the input-only stationarity condition
\begin{equation}
\mathcal H_k\bar{\mathbf u}+h_k=0,
\label{eq:cond_full_stationarity}
\end{equation}
with coefficients
\begin{equation}
\begin{aligned}
\mathcal H_k
&=\bar R+F_k^\top\bar{\mathbf Q}F_k,\\
h_k
&=F_k^\top\bar{\mathbf Q}
(\mathbf1_T\otimes e_k).
\end{aligned}
\label{eq:cond_full_coefficients}
\end{equation}

The same coefficients follow by substituting \eqref{eq:closed_form_state_map} directly into the objective:
\begin{equation}
J_k
=\frac12\bar{\mathbf u}^\top
\mathcal H_k\bar{\mathbf u}
+h_k^\top\bar{\mathbf u}+c_k,
\label{eq:cond_full_objective}
\end{equation}
where $c_k=\frac12\|\mathbf1_T\otimes e_k\|_{\bar{\mathbf Q}}^2$ is independent of the controls. Because $\bar R\succ0$ and $\bar{\mathbf Q}\succeq0$, the condensed Hessian satisfies $\mathcal H_k\succ0$, ensuring a unique optimum.

This condensation is exact for the frozen predictor and reduces the $15T$-dimensional primal--dual system to an optimization over $3T$ input variables. Input inequalities can be retained in this condensed formulation, but their inclusion requires solving the constrained problem rather than relying on \eqref{eq:cond_full_stationarity} alone. The following subsection introduces the additional input restriction that makes the decision dimension independent of $T$.

\subsection{Three-Variable Restricted Formulation}
\label{sec:structural_condensation}

To reduce the optimization to three decision variables, we retain only the current input $v=\mathbf u_{k|k}\in\mathbb R^3$ as a free variable and fix all future predicted inputs at zero. Define the selection matrix $S_T:=e_1\otimes I_3\in\mathbb R^{3T\times3}$, where $e_1=[1,0,\ldots,0]^\top\in\mathbb R^T$.
For $T=1$, $S_T=I_3$. The restricted sequence
is therefore
\begin{equation}
\bar{\mathbf u}=S_Tv
=\operatorname{col}(v,\mathbf0_{3(T-1)}).
\label{eq:sec2_restricted_sequence}
\end{equation}
Thus, $\mathbf u_{k+i|k}=0$ for $i=1,\ldots,T-1$, leaving three decision variables regardless of the horizon length. This restriction generally changes the optimum relative to the full-sequence problem. It is an additional design choice, rather than a consequence of applying only the first optimized input in receding-horizon control.

Using $F_k=L_T\otimes\mathbf B_k$ and $L_Te_1=\mathbf1_T$, the Kronecker-product identity gives
\begin{equation}
F_kS_T
=(L_Te_1)\otimes\mathbf B_k
=\mathbf1_T\otimes\mathbf B_k.
\end{equation}
Consequently, all predicted states satisfy
\begin{equation}
s_{k+i|k}=s_k+\mathbf B_kv,
\qquad i=1,\ldots,T.
\label{eq:sec2_restricted_prediction}
\end{equation}
For this input sequence, the frozen rollout coincides with the Euler bilinear rollout without heading normalization: the first step uses $\mathbf B(s_k)$, and subsequent zero inputs leave the predicted state unchanged. The horizon therefore accumulates state penalties without additional predicted motion.

Substituting $\bar{\mathbf u}=S_Tv$ into \eqref{eq:cond_full_objective} yields:
\begin{equation}
\begin{aligned}
J_k^{\mathrm{red}}(v)
&=\frac12v^\top H_Tv+g_T^\top v+c_k,\\
H_T&=S_T^\top\mathcal H_kS_T,\qquad
g_T=S_T^\top h_k.
\end{aligned}
\label{eq:cond_restricted_objective}
\end{equation}
The selector retains the first diagonal Hessian block and the first linear-coefficient block. Off-diagonal Hessian blocks generally remain nonzero, but their contributions vanish when the future inputs are fixed at zero.

Since $S_T^\top\bar R S_T=R$, the reduced coefficients can be written as
\begin{equation}
\begin{aligned}
H_T
&=R+(F_kS_T)^\top\bar{\mathbf Q}(F_kS_T),\\
g_T
&=(F_kS_T)^\top\bar{\mathbf Q}
(\mathbf1_T\otimes e_k).
\end{aligned}
\end{equation}
The repeated sensitivity $\mathbf B_k$ and the block-diagonal state weights then give
\begin{equation}
\begin{aligned}
H_T
&=R+(T-1)\mathbf B_k^\top Q\mathbf B_k
+\mathbf B_k^\top P\mathbf B_k,\\
g_T
&=(T-1)\mathbf B_k^\top Qe_k
+\mathbf B_k^\top Pe_k.
\end{aligned}
\end{equation}
Defining $W_T=(T-1)Q+P$ yields
\begin{equation}
\begin{aligned}
H_T&=R+\mathbf B_k^\top W_T\mathbf B_k,\\
g_T&=\mathbf B_k^\top W_Te_k.
\end{aligned}
\label{eq:closed_form_coefficients}
\end{equation}
Equivalently, the restricted cost is
\begin{equation}
J_k^{\mathrm{red}}(v)
=\frac12\|e_k+\mathbf B_kv\|_{W_T}^2
+\frac12\|v\|_R^2,
\label{eq:closed_form_objective}
\end{equation}
with $c_k=\frac12e_k^\top W_Te_k$. These expressions also holds for $T=1$, where $W_T=P$.

Thus, the restricted objective is equivalent to a one-step objective with state weight $W_T$; increasing $T$ changes this weight rather than extending the optimized sequence of future movements.

The reduced objective is strictly convex. Indeed, for any nonzero $z\in\mathbb R^3$,
\begin{equation}
z^\top H_Tz
=z^\top Rz+(\mathbf B_kz)^\top W_T(\mathbf B_kz)>0,
\end{equation}
because $R\succ0$ and $W_T\succeq0$. Thus, $H_T\succ0$ regardless of the rank of $\mathbf B_k$.

To discourage abrupt input changes, we add $\frac12\|v-\mathbf u_{k-1}\|_{R_\Delta}^2$, where $R_\Delta\succeq0$ and $\mathbf u_{k-1}$ is the previously applied input. At the first optimization, $\mathbf u_{-1}$ is set to the known previously applied input. Expanding this immediate-increment penalty gives
\begin{equation}
\begin{aligned}
\frac12\|v-\mathbf u_{k-1}\|_{R_\Delta}^2
={}&\frac12v^\top R_\Delta v
-v^\top R_\Delta\mathbf u_{k-1}\\
&+\frac12\mathbf u_{k-1}^\top
R_\Delta\mathbf u_{k-1}.
\end{aligned}
\end{equation}
Therefore, the modified coefficients are
\begin{equation}
\begin{aligned}
\widetilde H_T&=H_T+R_\Delta,\\
\widetilde g_T&=g_T-R_\Delta\mathbf u_{k-1}.
\end{aligned}
\label{eq:closed_form_smoothing}
\end{equation}
This penalty applies only to the immediate input increment, rather than to all
increments along the predicted sequence.

After omitting control-independent terms, the base controller solves
\begin{equation}
\begin{aligned}
v^\star=\arg\min_{v\in\mathbb R^3}\quad&
\frac12v^\top\widetilde H_Tv
+\widetilde g_T^\top v\\
\text{s.t.}\quad&
\mathbf u_{\min}\le v\le\mathbf u_{\max}.
\end{aligned}
\label{eq:closed_form_final_qp}
\end{equation}
The inequalities are componentwise. 

Since $\widetilde H_T\succ0$, the objective is strictly convex and coercive, ensuring a unique minimizer whenever the input bounds define a nonempty feasible set. The unconstrained solution $v^{\mathrm{uc}}=-\widetilde H_T^{-1}\widetilde g_T$ is optimal if it satisfies these bounds; otherwise, the constrained QP is solved. The resulting input $\mathbf u_k=v^\star$ is applied over the current sampling interval. At the next sample, the controller checks the stopping criterion and, if necessary, updates the model and reference before reoptimizing. Consequently, fixing future predicted inputs at zero does not require subsequent applied inputs to be zero.

The computational reduction follows from the closed-form coefficients in \eqref{eq:closed_form_coefficients} and \eqref{eq:closed_form_smoothing}, which incorporate the horizon through $W_T=(T-1)Q+P$ without constructing horizon-sized matrices. For fixed state and input dimensions, their assembly requires $\mathcal O(1)$ arithmetic operations and storage with respect to $T$. This property depends on $\mathbf A=I_6$, the frozen input matrix, the repeated stage weights and reference, and the zero-future-input restriction.

\subsection{Virtual-to-Physical Input Mapping}
\label{sec:input_mapping}

The controller optimizes the virtual inputs $\mathbf u=[u_s,u_x,u_y]^\top$, whereas the OncoReach system is actuated by insertion speed and tendon tensions $\boldsymbol\tau=[\tau_1,\tau_2,\tau_3]^\top$. Following \cite{kheradmand2026bilinear}, insertion speed is retained directly and the bending rates satisfy
\begin{equation}
u_x=u_s\kappa_x(\boldsymbol\tau),
\qquad
u_y=u_s\kappa_y(\boldsymbol\tau).
\label{eq:mapping_rates}
\end{equation}

Assuming identical tendon responses, equally spaced channels, and linear superposition of curvature contributions (see figure \ref{fig:OncoReach_overview}(b)), define
\begin{equation}
\begin{aligned}
\phi_j&=\frac{2\pi(j-1)}{3}-\theta_e,
\qquad j=1,2,3,\\
M(\theta_e)&=
\begin{bmatrix}
\cos\phi_1&\cos\phi_2&\cos\phi_3\\
\sin\phi_1&\sin\phi_2&\sin\phi_3
\end{bmatrix}.
\end{aligned}
\end{equation}
Using $\kappa(\tau_j)=c_\kappa\tau_j$ gives
\begin{equation}
\begin{bmatrix}\kappa_x\\\kappa_y\end{bmatrix}
=c_\kappa M(\theta_e)\boldsymbol\tau.
\label{eq:mapping_curvature}
\end{equation}
The implementation uses a tendon-channel angular offset of $\theta_e=\pi/4$ and a curvature--tension coefficient of $c_\kappa=3.7\times10^{-4}\, \mathrm{mm}^{-1}\mathrm{N}^{-1}$ for the OncoReach system shown in Figure~\ref{fig:OncoReach_overview}. This coefficient is specific to the needle--tissue configuration used for calibration \cite{kheradmand2026bilinear}.

For a specified virtual command, define
\begin{equation}
A(u_s):=c_\kappa u_sM(\theta_e),
\qquad
b:=\begin{bmatrix}u_x\\u_y\end{bmatrix}.
\label{eq:mapping_forward}
\end{equation}
The desired tensions satisfy $A(u_s)\boldsymbol\tau=b$. Because $M(\theta_e)$ has rank two and $M(\theta_e)\mathbf1_3=0$, the inverse mapping is generally nonunique: a common tension offset does not change the predicted curvature. We select a unique allocation by solving
\begin{equation}
\begin{aligned}
\boldsymbol\tau^\star
=\arg\min_{\boldsymbol\tau\in\mathbb R^3}\quad&
\frac12\|\boldsymbol\tau\|_2^2\\
\text{s.t.}\quad&
A(u_s)\boldsymbol\tau=b,\\
&\boldsymbol\tau\ge0.
\end{aligned}
\label{eq:mapping_inverse}
\end{equation}

\begin{figure}
    \centering
    \includegraphics[width=0.7\linewidth]{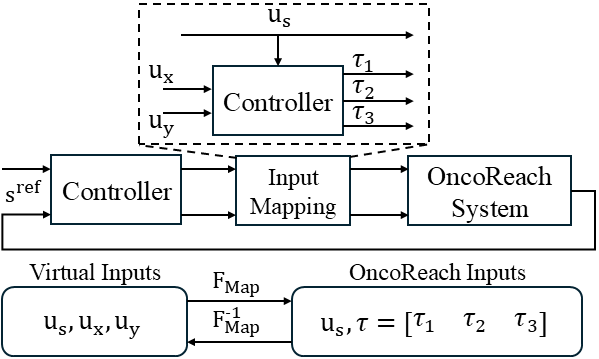}
    \caption{Overview of the proposed control framework}
    \label{fig: Control frame work diagram}
\end{figure}

Thus, the allocation minimizes squared tension while enforcing exact virtual-input matching. Algorithm~\ref{alg:input_mapping} summarizes the procedure and Figure \ref{fig: Control frame work diagram} shows the overview of the proposed control framework.

\begin{algorithm}[t]
\caption{Minimum-Norm Tendon Allocation}
\label{alg:input_mapping}
\begin{algorithmic}
\Require Virtual command $(u_s,u_x,u_y)$;
         calibrated $c_\kappa>0$ and $\theta_e$
\Ensure Tendon tensions $\boldsymbol\tau$
        and allocation status
\State $b\gets[u_x,u_y]^\top$
\If{$u_s=0$}
    \If{$b=0$}
        \State \Return $(\mathbf0_3,\mathrm{success})$
    \Else
        \State \Return $(\mathrm{NaN}\,\mathbf1_3,
                         \mathrm{infeasible})$
    \EndIf
\EndIf
\State Form $M(\theta_e)$ and
       $A\gets c_\kappa u_sM(\theta_e)$
\State Solve \eqref{eq:mapping_inverse}
       using \texttt{lsqlin}
\If{the solver reports success}
    \State \Return $(\boldsymbol\tau^\star,
                     \mathrm{success})$
\Else
    \State \Return $(\mathrm{NaN}\,\mathbf1_3,
                     \mathrm{solver\ failure})$
\EndIf
\end{algorithmic}
\end{algorithm}

\section{Contractive Constraint and Stability Considerations}
\label{sec:contractive_constraint}

The condensed tracking objective alone does not establish closed-loop stability, particularly because the line-of-sight heading reference changes as the tip moves, even for a fixed target. Motivated by the contractive MPC approach in \cite{martinez2026computationally}, we augment the optimization problem with a soft one-step contraction constraint. We derive equivalent LMI and SOC representations of the nominal hard constraint, establish feasibility of the relaxed problem, and characterize how slack and prediction mismatch affect the tracking-error bound.

\subsection{Tracking Error and Estimated Reference Drift}

Let $r_k:=s_{\mathrm{ref},k}$, $e_k:=s_k-r_k$, and $\mathbf B_k:=\mathbf B(s_k)$. For the unnormalized Euler model,
\begin{equation}
e_{k+1}=e_k+\mathbf B_k\mathbf u_k+\delta_k,
\qquad
\delta_k:=r_k-r_{k+1}.
\label{eq:contract_exact_error}
\end{equation}
The next line-of-sight reference depends on the next position and hence generally on the input being optimized.

For the fixed target, define
\begin{equation}
r(p):=
\begin{bmatrix}
p_{\mathrm{ref}}\\
(p_{\mathrm{ref}}-p)/\|p_{\mathrm{ref}}-p\|_2
\end{bmatrix},
\qquad p\ne p_{\mathrm{ref}}.
\end{equation}
At each active control step, the next position is estimated using the previously applied insertion speed:
\begin{equation}
\widehat p_{k+1|k}
=p_k+T_su_{s,k-1}\hat d_k.
\end{equation}
The simulations initialize $\mathbf u_{-1}=0$. To keep the estimated reference well-defined, we retain the current reference when the estimated position lies within the stopping tolerance:
\begin{equation}
\widehat r_{k+1|k}=
\begin{cases}
r(\widehat p_{k+1|k}),
& \|p_{\mathrm{ref}}-\widehat p_{k+1|k}\|_2
\ge\varepsilon_p,\\
r_k, & \text{otherwise}.
\end{cases}
\end{equation}
The estimated reference drift is
\begin{equation}
\widehat\delta_k=r_k-\widehat r_{k+1|k}.
\label{eq:contract_drift_estimate}
\end{equation}
Holding $\widehat\delta_k$ fixed during optimization gives the affine error prediction
\begin{equation}
\widehat e_{k+1|k}(v)
=e_k+\mathbf B_kv+\widehat\delta_k,
\label{eq:contract_predicted_error}
\end{equation}
where $v=\mathbf u_{k|k}$. Thus, the controller uses an estimated next reference rather than its input-dependent exact value.

\subsection{Nominal Contraction and Conic Reformulation}

Consider the quadratic candidate $V(e)=e^\top P_{\mathrm{lyap}}e$, where $P_{\mathrm{lyap}}\succ0$ is distinct from the terminal cost matrix $P$. Choose $Q_c=\alpha P_{\mathrm{lyap}}$ with $0<\alpha<1$. The desired nominal decrease is
\begin{equation}
V(\widehat e_{k+1|k}(v))-V(e_k)
\le-e_k^\top Q_ce_k.
\label{eq:contraction}
\end{equation}
Equivalently,
\begin{equation}
\widehat e_{k+1|k}^\top
P_{\mathrm{lyap}}\widehat e_{k+1|k}
\le e_k^\top(P_{\mathrm{lyap}}-Q_c)e_k.
\label{eq:contract_quadratic}
\end{equation}
Since $P_{\mathrm{lyap}}\succ0$, the Schur
complement gives the equivalent LMI
\begin{equation}
\begin{bmatrix}
e_k^\top(P_{\mathrm{lyap}}-Q_c)e_k
&\widehat e_{k+1|k}^\top P_{\mathrm{lyap}}\\
P_{\mathrm{lyap}}\widehat e_{k+1|k}
&P_{\mathrm{lyap}}
\end{bmatrix}\succeq0.
\label{eq:contract_lmi}
\end{equation}

This $7\times7$ matrix is affine in $v$ because the current state and drift estimate are fixed.

Let $P_{\mathrm{lyap}}=L^\top L$ and define $a:=\sqrt{1-\alpha}\in(0,1)$. Taking square roots in \eqref{eq:contract_quadratic} yields the equivalent second-order-cone (SOC) constraint
\begin{equation}
\|L(e_k+\mathbf B_kv+\widehat\delta_k)\|_2
\le\mathcal R(e_k),
\qquad
\mathcal R(e_k):=a\|Le_k\|_2.
\label{equation:ISS}
\end{equation}
Thus, the same nominal contraction condition can be imposed without a semidefinite constraint. If the prediction equals the actual next error and the hard constraint holds at every step, then $V(e_k)\le(1-\alpha)^kV(e_0)$. Neither reformulation establishes feasibility of this hard condition under the input bounds.

\subsection{Soft-Constrained Optimization}

To relax the contraction requirement, introduce a scalar slack $\epsilon\ge0$. Using the previously derived smoothed coefficients, the implemented controller solves
\begin{equation}
\begin{aligned}
\min_{v\in\mathbb R^3,\,\epsilon\ge0}\quad&
\frac12v^\top\widetilde H_Tv
+\widetilde g_T^\top v+\rho\epsilon^2\\
\text{s.t.}\quad&
\|L\widehat e_{k+1|k}(v)\|_2
\le\mathcal R(e_k)+\epsilon,\\
&\mathbf u_{\min}\le v\le\mathbf u_{\max},
\end{aligned}
\label{eq:optimization}
\end{equation}
where $\rho>0$ penalizes contraction slack. The controller applies $\mathbf u_k=v_k^\star$ and reoptimizes at each subsequent sample until the stopping criterion is met.

Problem \eqref{eq:optimization} has a convex quadratic objective, an SOC constraint, and linear bounds. For any $v$ in a nonempty input box and finite, well-defined current data,
\begin{equation}
\epsilon_{\mathrm{feas}}(v)
=\max\{0,\,
\|L\widehat e_{k+1|k}(v)\|_2-\mathcal R(e_k)\}
\label{eq:contract_feasible_slack}
\end{equation}
provides a feasible slack. Moreover, $\widetilde H_T\succ0$ and $\rho>0$ make the objective strictly convex and coercive. The feasible set is closed and convex; therefore, the relaxed problem has a unique minimizer. This establishes feasibility of the relaxed optimization, not of the hard contraction condition or successful solution by a particular numerical algorithm.

The weight $\rho$ balances contraction violations against tracking, effort, and smoothing. A finite quadratic penalty does not guarantee zero slack even when hard contraction is feasible, and positive slack does not necessarily imply active input bounds. 

The optimization contains four scalar decision variables. For fixed state and input dimensions, coefficient and constraint-data assembly require $\mathcal O(1)$ arithmetic and storage with respect to $T$. Actual execution time depends on the solver, tolerances, conditioning, and hardware.
\subsection{Effect of Slack and Prediction Mismatch}

To relate predicted contraction to the simulated
plant, define
\begin{equation}
\begin{aligned}
\eta_k&:=s_{k+1}-(s_k+\mathbf B_k\mathbf u_k),\\
w_k&:=\delta_k-\widehat\delta_k+\eta_k.
\end{aligned}
\end{equation}
Here, $w_k$ accounts for reference-estimation
error, the discrepancy between continuous-time
plant propagation and Euler prediction, and
numerical heading normalization. Whenever the
references are defined, $e_{k+1}
=\widehat e_{k+1|k}(v_k^\star)+w_k.
\label{eq:contract_mismatch}$
For an applied input--slack pair satisfying
the soft constraint, the triangle inequality
therefore gives
\begin{equation}
\sqrt{V(e_{k+1})}
\le a\sqrt{V(e_k)}+b_k,
\qquad
b_k:=\epsilon_k^\star+\|Lw_k\|_2,
\label{eq:contract_actual_bound}
\end{equation}
where $a=\sqrt{1-\alpha}\in(0,1)$.
Iterating over consecutive steps on which
these conditions hold yields
\begin{equation}
\sqrt{V(e_k)}
\le a^k\sqrt{V(e_0)}
+\sum_{j=0}^{k-1}a^{k-1-j}b_j.
\end{equation}
If $b_j\le\bar b$ uniformly, then
\begin{equation}
\sqrt{V(e_k)}
\le a^k\sqrt{V(e_0)}
+\frac{1-a^k}{1-a}\bar b.
\label{eq:contract_conditional_bound}
\end{equation}
This bound is conditional, the quadratic slack
penalty does not itself establish a uniform
bound on $b_k$. Thus, the formulation promotes
nominal contraction without guaranteeing
unconditional convergence of the actual
tracking error.

\section{Simulation Study}
\label{sec:simulations}

\subsection{Simulation Setup}

Numerical simulations assess the proposed controller's
positioning accuracy, reconstructed tendon demands, and
computational performance, using the bilinear MPC
of \cite{kheradmand2026bilinear} as a baseline.
Both controllers are evaluated on the OncoReach bilinear
plant for three fixed targets: $(5,-15,150)$,
$(-25,10,190)$, and $(35,40,230)\,\mathrm{mm}$,
denoted Targets~1--3, respectively.
Each trial begins at $p_0=\mathbf0_3$ with heading
$\hat d_0=[0,0,1]^\top$. The proposed controller initializes
$\mathbf u_{-1}=\mathbf0_3$ and uses the parameters listed
in Table~\ref{tab:simulation_parameters}.
Its prediction model uses forward Euler discretization,
whereas the simulated plant is propagated using the exact
continuous-time solution under a constant input over each
sampling interval.

\begin{table}[tb]
\centering
\caption{Proposed Controller Parameters}
\label{tab:simulation_parameters}
\small
\renewcommand{\arraystretch}{1.08}
\setlength{\tabcolsep}{4pt}
\begin{tabular}{@{}lc@{}}
\toprule
\textbf{Parameter} & \textbf{Value}\\
\midrule
\multicolumn{2}{@{}l}{\textit{Simulation}}\\
Sampling period $T_s$ & $0.1\,\mathrm{s}$\\
Horizon parameter $T$ & $10$\\
Position tolerance $\varepsilon_p$ & $0.1\,\mathrm{mm}$\\

\addlinespace
\multicolumn{2}{@{}l}{\textit{Objective weights}}\\
$Q$ & $\operatorname{blkdiag}(100I_3,5I_3)$\\
Terminal weight $P$ & $10Q$\\
Input weight $R$ & $\operatorname{diag}(1,10^4,10^4)$\\
Increment weight $R_\Delta$
& $\operatorname{diag}(0,2\times10^4,2\times10^4)$\\
\addlinespace
\multicolumn{2}{@{}l}{\textit{Bounds and contraction}}\\
Insertion speed $u_s$ & $[0,5]\,\mathrm{mm/s}$\\
Bending rates $u_x,u_y$ & $\pm0.008\,\mathrm{rad/s}$\\
$P_{\mathrm{lyap}}$ & $\operatorname{diag}(10,10,10,5,5,5)$\\
$(\alpha,\rho)$ & $(0.15,10^5)$\\
\bottomrule
\end{tabular}
\end{table}

\begin{figure}[tb]
\centering

\begin{subfigure}{0.72\columnwidth}
    \centering
    \includegraphics[width=\linewidth]
    {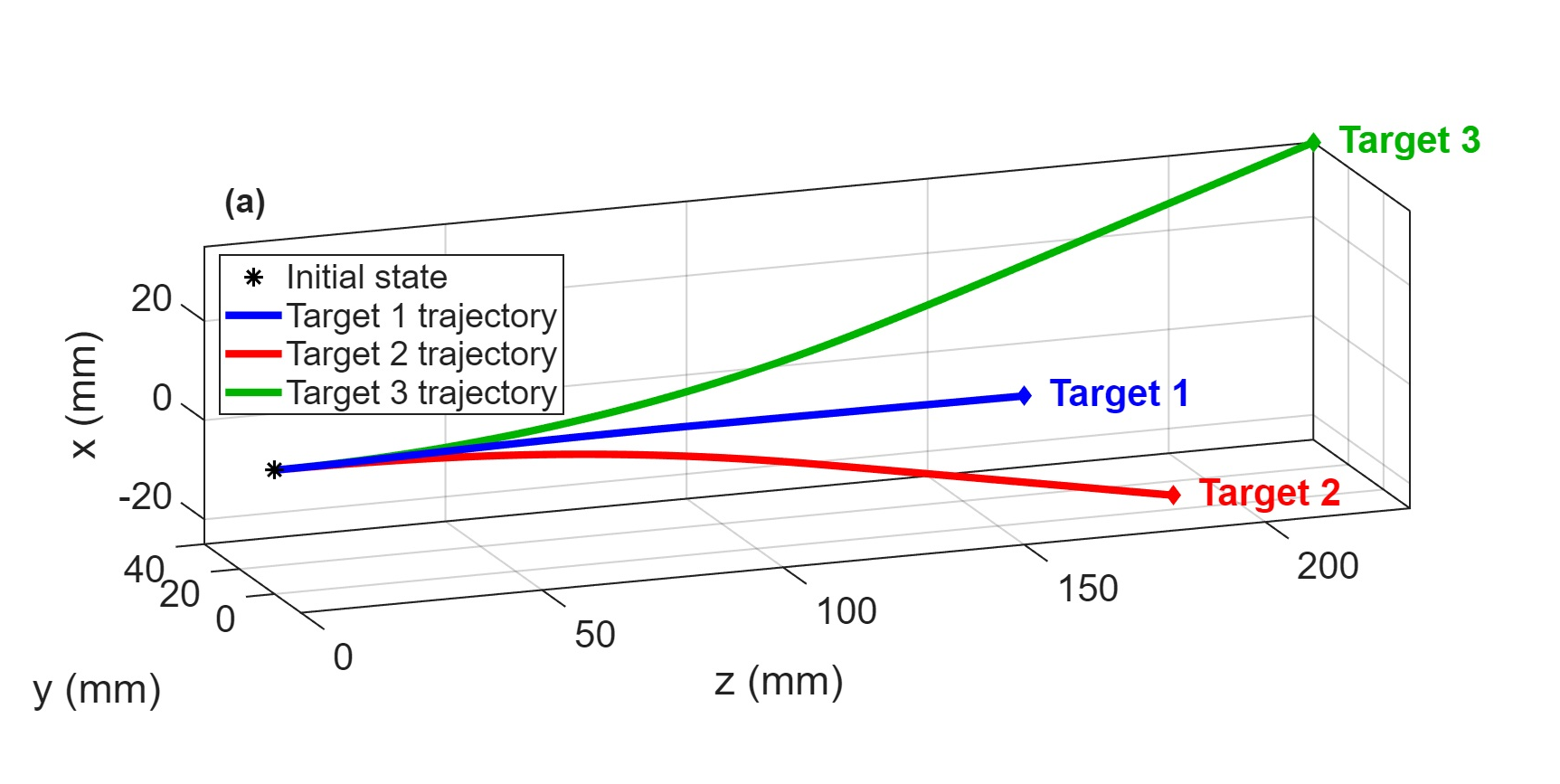}
    \label{fig:fixed_target_trajectories}
\end{subfigure}

\begin{subfigure}{0.72\columnwidth}
    \centering
    \includegraphics[width=\linewidth]
    {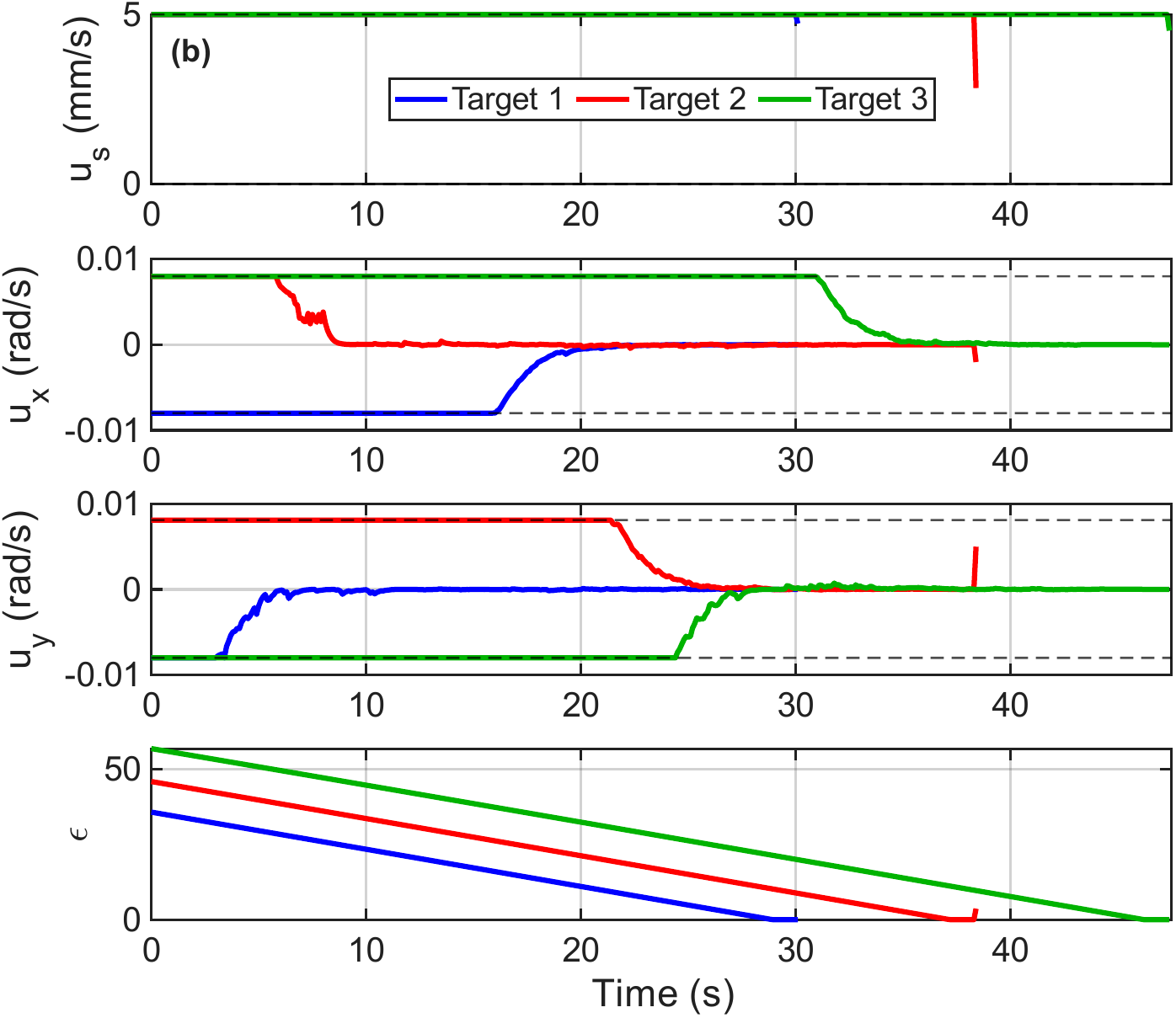}
    \label{fig:virtual_inputs_slack}
\end{subfigure}

\begin{subfigure}{0.72\columnwidth}
    \centering
    \includegraphics[width=\linewidth]
    {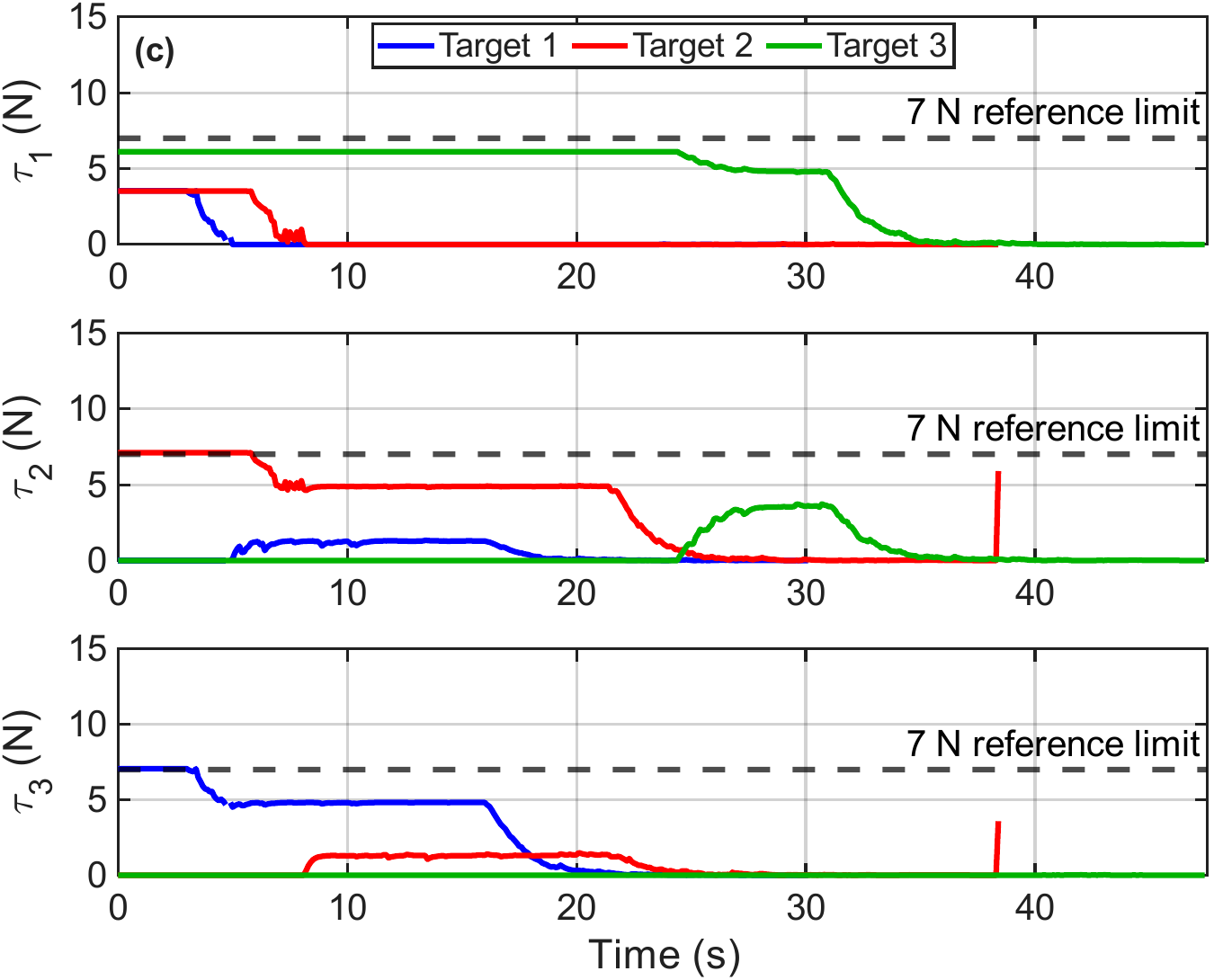}
    \label{fig:reconstructed_tensions}
\end{subfigure}

\caption{Proposed-controller results: (a) tip trajectories,
(b) virtual inputs and contraction slack, and
(c) reconstructed tendon tensions.}
\label{fig:Proposed_Results}
\end{figure}

\begin{figure}[tb]
\centering
\includegraphics[width=0.65\columnwidth]
{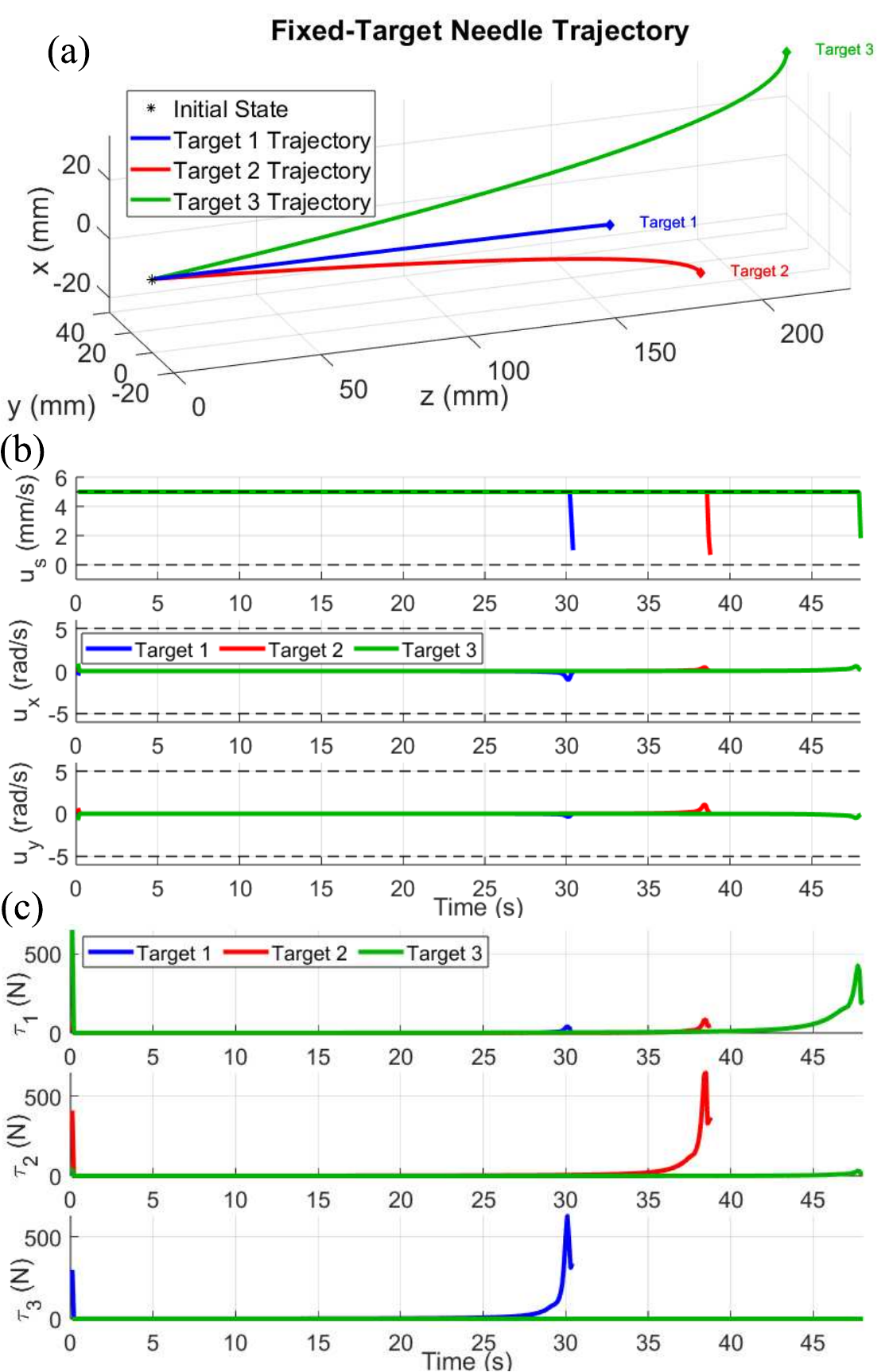}
\caption{Bilinear MPC results: (a) tip trajectories, (b) virtual inputs, and (c) reconstructed tendon tensions.}
\label{fig:Bilinear_Results}
\end{figure}

\subsection{Trajectories and Positioning Accuracy}

Figures~\ref{fig:Proposed_Results}(a) and \ref{fig:Bilinear_Results}(a) compare the fixed-target trajectories. Both controllers reach all three targets within the $0.1\,\mathrm{mm}$ position tolerance. The proposed trajectories exhibit gradual directional adjustments, whereas bilinear MPC shows more pronounced bends near the targets, particularly for Targets~2 and~3.

The proposed controller achieves $24.9$, $0.472$, and $23.8\,\mu\mathrm{m}$ for Targets~1--3, respectively, compared with $60.2$, $46.6$, and $47.5\,\mu\mathrm{m}$ for bilinear MPC. Thus, the proposed configuration produces smaller terminal errors for all three targets while exhibiting more gradual directional adjustments. These errors describe the simulated endpoints at the discrete stopping instants under the selected controller settings.

This behavior is consistent with the proposed controller's dynamic line-of-sight reference, which encourages heading alignment throughout the approach. Although bending inputs do not directly affect predicted position in the frozen model, the heading penalty promotes steering that affects subsequent motion through the updated plant state. The input-increment penalty also discourages abrupt changes in bending commands.

\subsection{Virtual Inputs and Contraction Slack}

Figure~\ref{fig:Proposed_Results}(b) shows that the proposed controller maintains insertion speed near $5\,\mathrm{mm/s}$ during most of the motion while applying sustained bending commands that gradually decrease as the heading aligns with the target. In contrast, the bilinear MPC inputs in Figure~\ref{fig:Bilinear_Results}(b) remain near zero on the displayed bending-rate scale before exhibiting sharp terminal changes accompanied by a rapid insertion-speed reduction. The proposed configuration thus distributes steering adjustments over the trajectory, reducing reliance on abrupt corrections near the target. This behavior is favorable for limiting reconstructed tendon demands, which depend on bending rates relative to insertion speed, although the different input bounds also influence the comparison. The bilinear MPC bending-rate bounds were set to $\pm5\,\mathrm{rad/s}$ because the tested tighter bounds led to solver-reported infeasibility and unsuccessful target reaching under the selected settings. 

With $\alpha=0.15$, zero slack requests a $15\%$ nominal quadratic-error decrease per update. The positive, generally decreasing slack indicates that this requirement is relaxed during the approach. Actual error contraction remains subject to reference-estimation and plant--predictor mismatch, as characterized by \eqref{eq:contract_conditional_bound}.

\subsection{Reconstructed Tendon Tensions}

Figures~\ref{fig:Proposed_Results}(c) and \ref{fig:Bilinear_Results}(c) highlight a substantial advantage of the proposed controller in reducing reconstructed tendon demands. While the bilinear MPC configuration exhibits terminal peaks of several hundred newtons, well above the experimental $7\,\mathrm{N}$ command cap reported in \cite{kheradmand2026bilinear}, the proposed configuration maintains peaks near $7\,\mathrm{N}$ with generally decreasing demands during insertion. This behavior is consistent with distributing steering adjustments over the approach, reducing reliance on late corrections. Such corrections are particularly demanding because the required tensions increase with the ratio of bending rate to insertion speed, as expressed in \eqref{eq:mapping_forward}.

The proposed configuration therefore achieves accurate target positioning with substantially lower peak tendon demands and avoids the large terminal tension surges observed in the baseline. This improvement reflects the combined controller design and selected input bounds.

\begin{figure}
    \centering
    \includegraphics[width=0.84\linewidth]{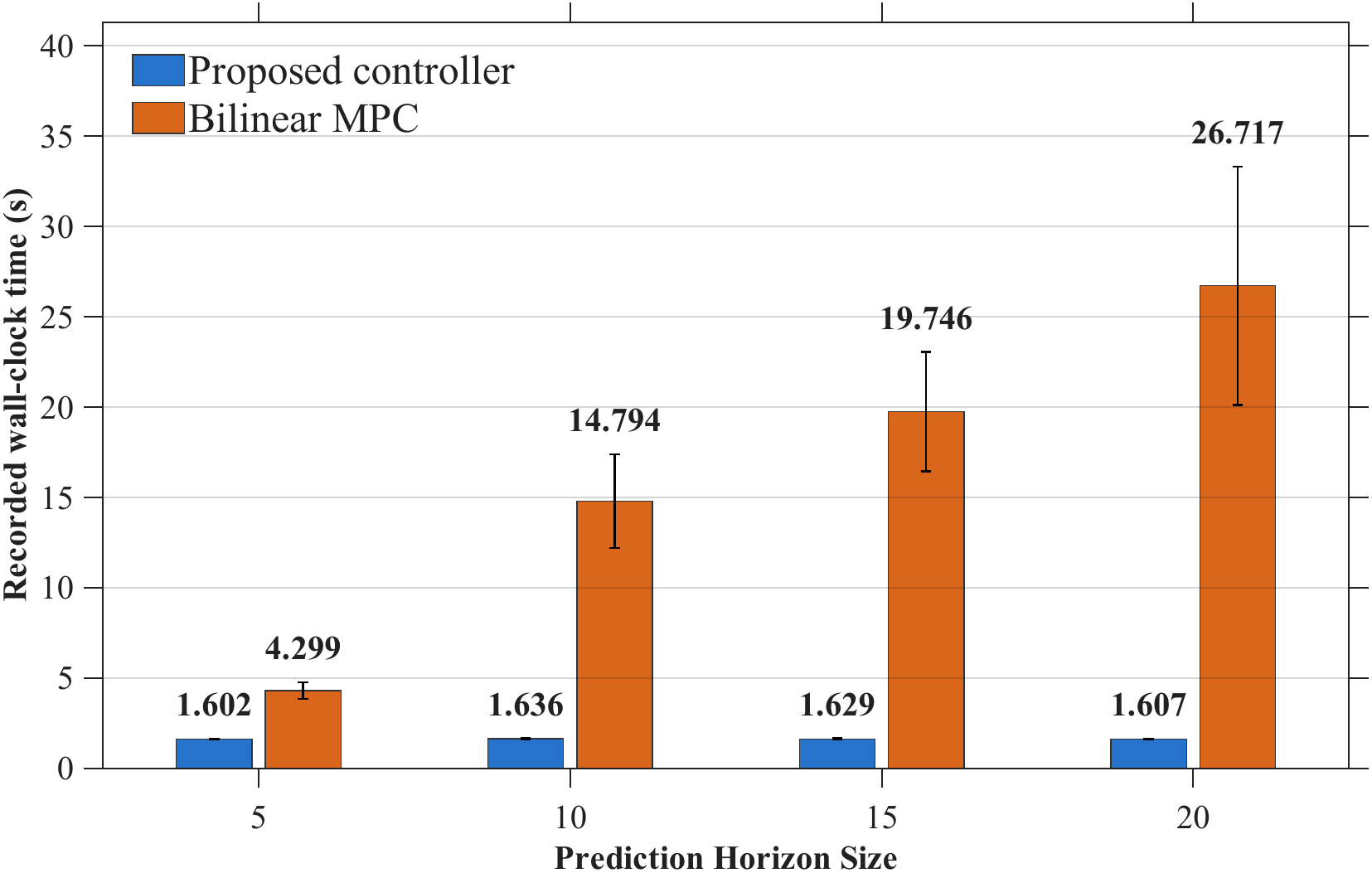}
    \caption{Mean wall-clock runtime versus prediction horizon.}
    \label{fig:runtime_comparison}
\end{figure}

\subsection{Computational Performance}
\label{sec:runtime_horizon}

We benchmark the proposed controller at prediction horizons $T\in\{5,10,15,20\}$, with three repetitions per horizon after discarding warm-up runs; the horizon order is randomized. Each repetition simulates all three targets, and its runtime is the total wall-clock time of the closed-loop simulation (control loop and plant propagation, excluding plotting).

Figure~\ref{fig:runtime_comparison} shows mean runtimes of $1.602$, $1.636$, $1.629$, and $1.607\,\mathrm{s}$ for $T=5$, $10$, $15$, and $20$, respectively. Across a fourfold increase in $T$, the means differ by only $0.034\,\mathrm{s}$ ($2.1\%$ of the smallest mean), which is comparable to the run-to-run variation and shows no monotonic trend. Runtime is therefore effectively independent of $T$ over the tested range.

This follows from the structure of the condensed problem. The optimization has four decision variables for any $T$, and coefficient assembly and storage are $\mathcal{O}(1)$ in $T$. Increasing the horizon only changes the accumulated state weight (e.g., $W_T=1009Q$ at $T=1000$ for $P=10Q$) and does not lengthen the optimized input sequence. Actual runtime may still vary with solver iteration counts and trajectory length.

In contrast, bilinear MPC optimizes $3N$ inputs, and its runtime grows with the horizon: the mean is $4.299$, $14.794$, $19.746$, and $26.717\,\mathrm{s}$ at the corresponding horizons, a roughly sixfold increase from the shortest to the longest.

Combined with the smaller terminal errors and lower reconstructed tendon demands reported above, these results show that the proposed controller achieves accurate positioning at a horizon-independent runtime for the evaluated configuration.

\section{Conclusion}
\label{sec:conclusion}

This paper presented an analytically condensed predictive controller for the OncoReach tendon-driven steerable stylet. Exact condensation of the frozen predictor and restriction to one free input vector yield a four-variable optimization with horizon-independent coefficient assembly and storage. A dynamic line-of-sight reference encourages heading alignment throughout the approach, while input smoothing discourages abrupt steering changes. A soft SOC constraint promotes nominal contraction, with feasibility of the relaxed problem and a conditional tracking-error bound established analytically.

For the three evaluated targets, the proposed controller achieved smaller terminal position errors and substantially lower reconstructed tendon demands than the bilinear MPC configuration of \cite{kheradmand2026bilinear}. Steering adjustments were distributed over the approach, reducing reliance on late bending corrections at low insertion speeds and avoiding the large terminal tension surges observed in the baseline. Successful positioning was achieved with bending-rate bounds of $\pm0.008\,\mathrm{rad/s}$, whereas the baseline used $\pm5\,\mathrm{rad/s}$ following unsuccessful trials with tighter bounds. These improvements reflect the combined controller design and selected settings.

Mean total runtime for the three-target simulations remained near $1.6\,\mathrm{s}$ across horizons of $5$--$20$, demonstrating approximately constant measured computation time over the tested range. Together, the results support the proposed formulation as a computationally efficient approach to nominal positioning with reduced reconstructed actuation demands. Future work will evaluate robustness to model uncertainty and measurement noise, and conduct matched computational comparisons and experimental validation.

\bibliographystyle{IEEEtran}
\bibliography{references}
\end{document}